\documentclass{article}
\PassOptionsToPackage{obeyspaces,spaces}{url}
\usepackage[sglblindworkshop, final]{neurips_2026}
\workshoptitle{Predictive AI Evaluation Competition}
\makeatletter
\renewcommand{\@noticestring}{Technical report, AIMS Predictive AI Evaluation Competition (NeurIPS 2026 Competition Track).}
\makeatother

\usepackage[utf8]{inputenc}
\usepackage[T1]{fontenc}
\usepackage{hyperref}
\usepackage{url}
\usepackage{booktabs}
\usepackage{amsfonts,amsmath,amssymb}
\usepackage{nicefrac}
\usepackage{microtype}
\usepackage{xcolor}
\usepackage{enumitem}
\usepackage{tabularx}
\usepackage{float}
\usepackage{listings}
\newcommand{\B}[1]{B_{#1}}
\DeclareUrlCommand\code{\urlstyle{tt}}
\makeatletter
\g@addto@macro\UrlBreaks{\do\_\do\=\do\,}
\makeatother
\setlist{nosep,leftmargin=*}
\newcolumntype{Y}{>{\raggedright\arraybackslash}X}
\newcolumntype{P}[1]{>{\raggedright\arraybackslash}p{#1}}

\title{What Transfers to an Unseen Benchmark?\\Lessons in Predicting AI Correctness at PAIEC 2026}

\author{%
  Yuki Odahara\thanks{Equal contribution.}
  \quad Daisuke Takahashi\footnotemark[1]
  \quad Take Yo\footnotemark[1]
  \quad Xinyi Zhao\thanks{Corresponding author.} \\
  Laboro.AI Inc. \\
  \texttt{\{yuki.odahara, daisuke.takahashi, yo, zhao\}@laboro.ai}
}

\begin{document}

\maketitle

\begin{abstract}
We describe our participation in the AIMS Predictive AI Evaluation Competition 2026, which asks how likely a subject is to answer an item correctly on benchmarks never seen in training. Rather than advocating a single method, we report what we tried, what worked and what did not, and we compare how much each kind of information would be worth with how much of it we could recover. The clearest lessons concern the benchmark's overall difficulty, which training data cannot predict but other subjects' labels can supply once they arrive, and the subjects and items themselves, whose strength and difficulty carry over to new benchmarks only as far as they can be estimated, which is not yet far. Our selected submission relies on revealed labels alone and clearly improves on the organizer baseline.
\end{abstract}

\section{Introduction}
\label{sec:intro}

Measuring how well an AI system performs on a benchmark requires running it on every item. This is costly for agentic tasks, which involve long interactions with tools and environments, and it must be repeated whenever a new system or benchmark appears. \emph{Predictive evaluation} instead aims to forecast performance without running the system~\citep{polo2024tinybenchmarks,zhou2025adele,park2025anticipatory}. The AIMS Predictive AI Evaluation Competition 2026 (PAIEC)~\citep{paie2026} poses this problem at the level of individual items: given descriptions of an AI system (a \emph{subject}) and of a task (an \emph{item}), predict the probability that the subject answers the item correctly. The problem is hard for two reasons. First, the test benchmarks are disjoint from the training benchmarks, so anything learned in training is useful only when it carries over to benchmarks with different content, grading and subject populations. Second, the only evidence specific to a test benchmark is a small number of labels, the observed outcomes of at most 31 items per subject--benchmark pair, revealed one stage at a time during evaluation, with predictions scored at every stage.

This report describes our participation in PAIEC 2026. Rather than advocating a single method, it gives a systematic account of the approaches we explored, organized around three questions: how the labels revealed at test time should be used, whether the difficulty of an item can be inferred solely from its content, and whether choosing which labels to reveal improves prediction. For each question, we report what we tried, which ideas succeeded and which failed, and why we think they did.

We summarize our findings in five takeaways, each developed with its supporting evidence in Sec.~\ref{sec:takeaways}.
\begin{itemize}
  \item A new benchmark's level cannot be predicted from training data, so it should start at 0.5 and no prior should claim one (Sec.~\ref{sec:t1}).
  \item Once labels arrive, other subjects' labels supply the level, and they help only when used as the subject's starting point rather than as evidence about the subject (Sec.~\ref{sec:t2}).
  \item A model's strength carries over to a new benchmark only as well as its ranking against the other subjects is estimated, and the rankings available to us are poor (Sec.~\ref{sec:t3}).
  \item Item difficulty would be worth more than any other information, but item content predicts it too weakly to pay off (Sec.~\ref{sec:t4}).
  \item Choosing which labels to reveal pays only once item difficulty can be estimated well, which it cannot yet be (Sec.~\ref{sec:t5}).
\end{itemize}

\section{Task, data and evaluation}
\label{sec:task}

\subsection{Task and metric}

A submission implements a function \code{predict(input, labeled)} that returns a probability. The \code{input} describes one subject and one item as plain strings. The subject is described by \code{normalized_name}, \code{provider}, \code{release_date}, \code{access_date}, \code{harness}, \code{harness_version}, \code{reasoning_effort} and \code{subject_features_extra}; the item by \code{item_content}, \code{item_features}, \code{interactors} and an anonymous \code{benchmark_id} that cannot be matched to any training benchmark. The second argument, \code{labeled}, holds every label revealed so far in the evaluation as \code{[[subject, item], label]} triples, across all sampled subject--benchmark pairs; in particular, it includes other subjects' labels on the same benchmark. A submission may also provide an optional \code{labeling.py} that accepts or rejects candidate items for labeling. Candidates arrive one at a time in a fixed random order, and a rejected item never returns.

Scoring proceeds per subject--benchmark pair. Each pair with at least 80 items is split in half into an acquisition pool, from which labels are revealed, and an evaluation pool, on which predictions are scored; the item being predicted is therefore never itself labeled. After 0, 1, 3, 7, 15 and 31 labels have been revealed, the Brier score $\B{k}$ is computed on the evaluation pool, and the pair's score is
\begin{equation}
  \mathrm{ALC} = 0.1\,\B{0} + 0.2\,\B{1} + 0.2\,\B{3} + 0.2\,\B{7} + 0.2\,\B{15} + 0.1\,\B{31},
\end{equation}
averaged with equal weight over pairs. Predicting 0.5 everywhere gives exactly 0.2500 on any data.

\subsection{Data}

All training used the six benchmarks of measurement-db~\citep{measurementdb} at revision \code{bc8204d8}, summarized in Table~\ref{tab:data}. The benchmarks cover competition mathematics, document retrieval, software engineering, web agents and research code, and they vary widely in base rate, from 0.22 on multi\_swebench to 0.78 on mmdocrag. They also share few subjects: 98 of the 132 models (74\%) and 265 of the 287 subjects (model $\times$ harness configurations) appear in only one benchmark, and the pairwise Jaccard overlap of model sets is 0.105--0.262.

\begin{table}[t]
  \centering
  \small
  \caption{Training data (measurement-db, revision \texttt{bc8204d8}). Mean accuracy weights subjects equally.}
  \label{tab:data}
  \begin{tabular}{@{}lrrrr@{}}
    \toprule
    Benchmark & Responses & Items & Subjects & Mean acc. \\
    \midrule
    matharena         & 92,944  & 1,755 & 104 & 0.610 \\
    mmdocrag          & 342,695 & 2,000 & 68  & 0.778 \\
    multi\_swebench   & 57,975  & 2,126 & 82  & 0.220 \\
    real\_webagents   & 4,449   & 233   & 33  & 0.355 \\
    researchcodebench & 6,784   & 212   & 31  & 0.353 \\
    swe\_rebench      & 67,074  & 6,306 & 1   & 0.479 \\
    \midrule
    Total             & 571,921 & 12,632 & 287 & -- \\
    \bottomrule
  \end{tabular}
\end{table}

\subsection{Evaluation setups}
\label{sec:eval}

Our main offline setup, which we call \emph{local evaluation} (``lobo-s3''), holds out one training benchmark at a time and replays the platform's protocol on it. Each run, an \emph{episode}, draws about 12 subject--benchmark pairs from the held-out benchmark, splits each pair's items into 40 that can be labeled and 40 that are scored, and reveals labels across all pairs up to each budget. The five benchmarks with more than one subject are each held out with three random draws, giving 15 episodes, which are saved once so that every approach is scored on the same ones. We count a change as an improvement only if it lowers the mean ALC and does not make the worst held-out benchmark worse, and we confirm on a second set of ten draws (``lobo-s10''). Because every episode comes from a single benchmark, about 12 subjects share it, more than in the online draws.

Two simulators replay the protocol on the training data to answer narrower questions. The streaming simulator draws one or two subjects per benchmark, as the online draws do, and some of its runs use only the items for which we have rubric ratings. The oracle simulator fits each item's difficulty and its discrimination, that is, how sharply it separates stronger from weaker subjects, on the held-out benchmark's own answers, so its results are upper bounds rather than achievable scores.

Finally, we made formative submissions to the online platform. Each is scored on a new random draw of 8--9 pairs, usually with one or two subjects per benchmark, so identical code scores very differently from one submission to the next. We therefore use online scores only as a sanity check and compare methods offline.

\section{Approach}
\label{sec:model}

\subsection{Formulation}
\label{sec:terms}

At prediction time the platform asks, for subject $s$ and item $i$ of an unseen benchmark, how likely $s$ is to answer $i$ correctly. Besides the attributes of $s$ and $i$, the only evidence about the benchmark is the set of labels already revealed in this evaluation, for $s$ and for other subjects. All our approaches share one formulation, in which the benchmark's level, the subject's strength and the item's difficulty add on the logit scale:
\begin{equation}
  \label{eq:model}
  \operatorname{logit} p \;=\; \operatorname{logit}(\text{level}) + \text{strength}_s + \text{difficulty}_i.
\end{equation}
Each term is defined by the information it draws on; how it is estimated from that information is a separate choice, described after the terms. Which term carries the information depends on the budget: with 0--3 labels, the level and the ranking of subjects dominate; with 7--31 labels, the subject's own record and item-level evidence dominate. This subsection describes the shared formulation; Sec.~\ref{sec:approaches} describes how individual approaches depart from it.

\paragraph{Level.}
The level is the base rate of the benchmark in this evaluation. For subject $s$ it is the accuracy of all \emph{other} subjects' revealed labels on the same \code{benchmark_id},
\begin{equation}
  \label{eq:level}
  \text{level}_s = \frac{k_{-s}}{n_{-s}},
\end{equation}
where $k_{-s}$ of the $n_{-s}$ labels of the other subjects are correct. The subject's own labels are left out because the strength term uses them. Before any label exists the level rests on a prior of 0.5.

\paragraph{Subject strength.}
The strength term is how far the subject's own accuracy sits from the level. In its simplest form, with $k_s$ of the subject's $n_s$ labels correct,
\begin{equation}
  \label{eq:strength}
  \text{strength}_s = \operatorname{logit}\frac{k_s}{n_s} - \operatorname{logit}(\text{level}_s),
\end{equation}
and in practice each label is read against the difficulty of the item it was obtained on. Eqs.~\eqref{eq:level} and~\eqref{eq:strength} give what the two terms measure; how they are estimated from only a few labels is described under Estimation below. The strength term can also carry a prior from training data. Let $s_{\text{model}}$ be the strength of the subject's model estimated from the training benchmarks, and $\overline{s}_{\text{seen}}$ the mean of $s_{\text{model}}$ over the subjects seen so far on this \code{benchmark_id}. The prior contributes
\begin{equation}
  \label{eq:prior}
  C \cdot \frac{\kappa}{\kappa + n_s} \cdot \big(s_{\text{model}} - \overline{s}_{\text{seen}}\big),
\end{equation}
where $\kappa$ is the prior strength of the estimator (below) and $C$ is a fitted scale. The prior is \emph{centered} within the episode, so it ranks the subjects present without claiming a level, and it \emph{decays} as the subject's own labels arrive, so it is not counted on top of them.

\paragraph{Item difficulty.}
Whether $s$ answers $i$ depends on $s$'s strength relative to $i$'s difficulty, as in item response theory. The difficulty term can be filled from two kinds of information. From labels,
\begin{equation}
  \label{eq:diff-labels}
  \text{difficulty}_i = d_{\text{item}} + d_{\text{group}} + d_{\text{sg}},
\end{equation}
where $d_{\text{item}}$ is estimated from other subjects' labels on item $i$ itself; $d_{\text{group}}$ from labels on items sharing an \code{item_features} value with $i$ (a \emph{group}, such as the same competition, programming language, website or paper), which stand in for $i$ before any label on it exists; and $d_{\text{sg}}$, a subject $\times$ group interaction, from the subject's own labels on the group, allowing for a subject that is unusually strong or weak on one group. Because the benchmark is anonymous, the grouping key is chosen inside the episode from the keys present in \code{labeled}. From text,
\begin{equation}
  \label{eq:diff-text}
  \text{difficulty}_i = -\hat b_i,
\end{equation}
where $\hat b_i$ is the item's difficulty on the IRT scale (higher is harder) predicted from its content before any label exists, by an LLM rating or a regression on text features.

\paragraph{Estimation.}
Every term starts from a default value and moves away from it as labels arrive. We use two ways of doing this, and Table~\ref{tab:approaches} shows which approach uses which. The first is \emph{shrinkage}. An estimate from $k$ correct answers out of $n$ labels is pulled toward a target $m$ by $\kappa$ imaginary labels,
\begin{equation}
  \label{eq:shrink}
  \hat p = \frac{k + \kappa m}{n + \kappa},
\end{equation}
so that with $\kappa = 3$ three real labels count as much as the target; results are flat for $\kappa$ from 0.5 to 8. The target is 0.5 for the level and zero for every $d$ term, so that a term adds nothing until labels arrive. Each label is also judged against what was expected of it, so that a correct answer from a weak subject says more about an item than one from a strong subject. The second way computes the exact posterior of the level and the subject's strength on a grid. It is used by the approaches that take item difficulty from text.

\paragraph{Label selection.}
A submission may also choose which items get labeled. As in adaptive testing, the most informative items are those on which the subject has about an even chance and those with high discrimination $\alpha$. We studied a policy that scores each candidate by $\alpha^2 p(1 - p)$ and accepts the best ones as they arrive in the stream, on the oracle simulator only.

\subsection{Approaches}
\label{sec:approaches}

Table~\ref{tab:approaches} lists the approaches that the rest of the report compares; approaches built only to test a single point are described where that point is made. The shrinkage block adds the terms of Sec.~\ref{sec:terms} one at a time, up to the selected submission, and \code{llm_target} lets the holistic rating set where the item term starts, so that labels move it from there.

The posterior approaches take item difficulty from the item's content in three ways. The holistic rating asks an LLM, once per item, what share of current frontier systems would be graded correct. The rubric ratings ask an LLM to score each item on 18 features, and a ridge regression maps the scores to difficulty. The 18 features are either the demand dimensions of ADeLe~\citep{zhou2025adele}, which rate what an item asks of a human reader, or those of a solution-focused rubric of our own, which rate what it takes to solve the item, since the subjects are agents. The rubric draws on measures from earlier work~\citep{liu2026bridge,meng2024empirical}. The embedding approaches map text embeddings to difficulty with one ridge regression per training benchmark, chosen by a router. Appendix~\ref{app:prompts} gives the holistic prompt, Appendices~\ref{app:rubric} and~\ref{app:adele} give the two rubrics, and Appendix~\ref{app:models} lists the models behind them.

The Level prior column of Table~\ref{tab:approaches} shows where the level starts before any label. Most approaches start it at 0.5. \emph{Fixed} sets it to the level of the training benchmark that the router assigns the item to. \emph{Mixture} gives that level a weight of 0.7, with a standard deviation of 1 on the logit scale, and gives 0.5 a weight of 0.3, with a variance of 1.27, which is the variance of the six training levels. With no labels, a mixture places the prediction between the routed level and 0.5. As labels arrive, the level moves toward whichever value fits them.

\begin{table}[t]
  \centering
  \small
  \caption{Approaches that serve as a baseline or a point of comparison in this report. Local: ALC in local evaluation (lobo-s3); ``sim.'' marks approaches evaluated only on a simulator (Sec.~\ref{sec:eval}). Online: mean formative score over the number of submissions in parentheses; each submission is scored on its own random draw, so online scores are not comparable across rows. Level prior: where the level starts before any label, either 0.5, fixed at the level of the routed training benchmark, or a mixture of the two. Difficulty (text): the holistic LLM rating, text embeddings, the ADeLe rubric or the solution-focused rubric (Sec.~\ref{sec:approaches}). Bold: the selected submission.}
  \label{tab:approaches}
  \setlength{\tabcolsep}{4pt}%
  \begin{tabularx}{\linewidth}{@{}P{0.18\linewidth}P{0.1\linewidth}P{0.15\linewidth}P{0.19\linewidth}Yrr@{}}
    \toprule
    Approach & Level prior & Strength & Difficulty (labels) & Difficulty (text) & Local & Online \\
    \midrule
    \multicolumn{7}{@{}l}{\emph{Organizer baselines}} \\
    \code{constant} & 0.5 & -- & -- & -- & 0.2500 & 0.250 (1) \\
    \code{own_mean} & -- & own mean & -- & -- & 0.2226 & -- \\
    \midrule
    \multicolumn{7}{@{}l}{\emph{Shrinkage estimator}} \\
    \code{nested} & 0.5 & $d_{\text{subject}}$ & -- & -- & 0.1917 & -- \\
    \code{item_terms} & 0.5 & $d_{\text{subject}}$ & $d_{\text{item}} + d_{\text{group}}$ & -- & 0.1852 & -- \\
    \textbf{\texttt{centered\_prior}} & 0.5 & $d_{\text{subject}} + d_{\text{prior}}$ & $d_{\text{item}} + d_{\text{group}} + d_{\text{sg}}$ & -- & \textbf{0.1828} & 0.189 (22) \\
    \code{llm_target} & 0.5 & $d_{\text{subject}}$ & $d_{\text{item}} + d_{\text{group}}$ & holistic & 0.1839 & 0.186 (1) \\
    \midrule
    \multicolumn{7}{@{}l}{\emph{Posterior estimator}} \\
    \code{holistic} & 0.5 & own labels & -- & holistic & 0.1890 & 0.205 (1) \\
    \code{no_text} & 0.5 & own labels & -- & -- & sim. & 0.199 (5) \\
    \code{embed_fixed} & fixed & own labels & -- & embedding & sim. & 0.199 (5) \\
    \code{embed} & mixture & own labels & -- & embedding & 0.1924 & 0.189 (5) \\
    \code{adele} & mixture & own labels & -- & ADeLe & sim. & 0.203 (1) \\
    \code{rubric} & mixture & own labels & -- & rubric & sim. & 0.179 (1) \\
    \bottomrule
  \end{tabularx}
\end{table}

\subsection{Selected submission}
\label{sec:selected}

The selected submission is \code{centered_prior}, delivered to the organizers as \code{shrinkage_centered_prior}. It is the formulation of Eq.~\eqref{eq:model} with all the label-derived terms of Sec.~\ref{sec:terms}, each estimated by shrinkage, and its predictions are clipped to $[0.02, 0.98]$. It ships without \code{labeling.py}, so the platform chooses which labels to reveal; it makes no network or API calls and needs only the Python standard library. Only one of its constants was chosen by looking at results; the others were fixed early or fitted on the training benchmarks alone.

In local evaluation it reaches ALC 0.1828, with matharena as its worst benchmark (0.1994), and 0.1847 on the ten-draw confirmation set. Online, 22 submissions of the identical code scored 0.1888 on average, from 0.162 to 0.214 depending on the random draw.

We chose it because it had the lowest mean ALC in local evaluation, did not make the worst benchmark worse, held up on the confirmation set and is easy to rerun. The online scores could not help with this choice: 22 submissions of it and 21 of its predecessor, which lacks the subject $\times$ group term and the training prior, differ on average by 0.0004, far less than identical code varies from one submission to the next. The closest alternative, \code{llm_target} (0.1839), depends on an API and can be rerun exactly only from our cached ratings.

\section{Takeaways}
\label{sec:takeaways}

Before building for any kind of information, we measured what it would be worth if it were known exactly. Table~\ref{tab:ceilings} sets each of these oracle ceilings beside the most our approaches recovered of it; the rows come from different setups and are meant to be read one at a time. In every row we recovered only a small part of the ceiling, and none of it for the benchmark's level. The takeaways follow the order in which a prediction is built. T1 and T2 concern the benchmark's level, which training data cannot set but other subjects' labels can, once they arrive. T3 and T4 concern the subject and the item, whose strength and difficulty carry over to a new benchmark only as well as they can be estimated. T5 concerns the choice of which labels to reveal, which pays only once item difficulty can be estimated well.

\begin{table}[t]
  \centering
  \small
  \caption{What each kind of information would be worth if known exactly (oracle ceiling), and the most our approaches recovered of it. Negative numbers are reductions in ALC, or in $\B{0}$ where marked. Ceilings and recovered gains come from different setups across rows (local evaluation, except label selection on the oracle simulator), so rows are not comparable with each other; shares are rounded.}
  \label{tab:ceilings}
  \begin{tabularx}{\linewidth}{@{}P{0.22\linewidth}P{0.2\linewidth}Yrr@{}}
    \toprule
    Information & Oracle ceiling & Best recovered & Share & \\
    \midrule
    Benchmark level & $-0.055$ at $\B{0}$ & none; best training-data estimator $+0.0025$ at $\B{0}$ & 0\% & T1 \\
    Subject strength & $-0.0078$ & $-0.0007$, training-data prior (\code{centered_prior}) & 9\% & T3 \\
    Item difficulty & $-0.0662$ & $-0.0014$, LLM rating of the content (\code{llm_target}) & 2\% & T4 \\
    Label selection & $-0.0057$ & about 0 at today's difficulty quality & $\approx$0\% & T5 \\
    \bottomrule
  \end{tabularx}
\end{table}

\subsection{T1: Training data cannot set a benchmark's level; start at 0.5}
\label{sec:t1}

Before the first label, everything the predictor knows about a held-out benchmark comes from training data, and knowing its level would be worth a lot: it would lower $\B{0}$ from 0.2500 to 0.1954. No estimate of it from training data came close. In local evaluation, twelve estimators, from borrowed training levels to corrections based on the subject roster, scored between 0.2525 and 0.3504 at $\B{0}$, all worse than the constant 0.5. Online, \code{embed_fixed}, which fixes the level at that of the training benchmark the item is routed to, lost to 0.5 in all five runs. \code{embed}, which differs only in starting the level from a mixture of that level and 0.5, lowered $\B{0}$ by 0.025 against it, with a standard error of 0.009. It did not clearly beat 0.5, though, gaining only 0.010 with a standard error of 0.008, part of which may come from ranking items by text difficulty. We read its gain as coming from the move toward 0.5, not from the training level.

The reason, as far as our data show, is that the one signal that correlates with the level is misleading and the rest carry none. Harder benchmarks tend to be run on subjects built on stronger models, as judged from the training-data strength table, so the subject roster suggests 0.754 for multi\_swebench, the hardest benchmark, and 0.267 for mmdocrag, the easiest (Table~\ref{tab:data}). The inputs themselves carry no level signal. On a 153-benchmark public pool, neither item text nor model names predicted the level, whatever the number of training benchmarks from 5 to 120.

What helps instead is to set the level's prior to 0.5. In the label-driven approach, switching the subject's shrinkage target from the training-data mean to 0.5 took ALC from 0.1984 to 0.1917 and $\B{0}$ from 0.3146 to 0.2500; on the streaming simulator, replacing a training-mean level prior by one at 0.5 took ALC from 0.2175 to 0.2145 and $\B{0}$ from 0.2626 to 0.2500. Fixing the level at 0.5 also constrains every other prior, because at $\B{0}$ the Brier score splits into a term for the mean prediction and a term that rewards correct ranking regardless of the mean~\citep{brier1950verification,gneiting2007strictly}, so a prior whose mean is not zero shifts the mean and claims a level. Each prior is therefore \emph{centered} within the episode~\citep{mundlak1978pooling,bell2015explaining}, by subtracting its mean over the subjects (or items) seen so far, so that it ranks them without saying how hard the benchmark is. The cost of not doing so is measured in \code{llm_target}, where the LLM difficulty rating used as it is raised $\B{0}$ to 0.2551, while the same rating centered lowered it to 0.2476. The same holds in \code{centered_prior}, where the training-data strength prior added as it is lost to 0.5 at $\B{0}$, while the same prior centered lowered $\B{0}$ from 0.2500 to 0.2468.

\subsection{T2: Other subjects' labels set the level; use them as a starting point, not as evidence}
\label{sec:t2}

Once labels arrive, the level that training data could not supply (T1) can be read from the other subjects on the same benchmark. Their labels tell how hard the benchmark is, not how good this subject is, and how they are used decides whether they help. Used as the \emph{starting level} that the subject's own labels then overwrite, they gave our largest single gain ($-0.0183$) and helped at every budget. Mixed into the subject's own average as if they were its evidence, the same labels made things worse overall ($+0.0017$), helping at $\B{1}$ (0.2552 $\to$ 0.2143) but hurting at $\B{31}$ (0.1715 $\to$ 0.2022).

We attribute the difference to timing. Other subjects' labels say how hard the benchmark is from the first budget on, while the subject's own labels say where it stands only after several have arrived. Mixing the two lets the other subjects' noise dilute the subject's own record at high budgets; a starting level that the subject's labels overwrite hands control over to them as they accumulate, through the shrinkage weights. The selected submission uses other subjects' labels in exactly this way.

\subsection{T3: Model strength transfers only as well as the ranking is estimated}
\label{sec:t3}

The items change from benchmark to benchmark, but many of the models behind the subjects recur, so a model's relative strength is one of the few things the disjoint-benchmark rule leaves transferable. Knowing each subject's true held-out strength would be worth $-0.0078$ in local evaluation, but how much of that a prior recovers depends on whether it puts the subjects in the right order, not on how far it shifts each one. To see how ranking quality matters, we added random noise to the true strengths, which produces priors whose ranking agrees with the truth to a known degree. A rank correlation with true strength of 0.74--0.92 recovers $-0.0058$, 0.42--0.79 recovers $-0.0040$ and 0.18--0.54 recovers $-0.0020$. The rankings we could obtain fall below this range. Strengths derived from subject metadata agree with the truth at only 0.10--0.41 and gain $-0.0002$ in \code{metadata_prior}.

We see three reasons why the obtainable ranking is poor. Most strengths are estimated from a single benchmark, since 74\% of models appear in only one (Sec.~\ref{sec:task}), and a strength estimated there absorbs the model's affinity for that benchmark. Even where a model appears in several benchmarks, its rank does not carry over reliably. Across pairs of training benchmarks, the rank correlation of model accuracy is $+0.90$ between multi\_swebench and researchcodebench and $+0.69$ between matharena and multi\_swebench, but $-0.13$ between matharena and mmdocrag, on 8--12 shared models each. And on some benchmarks the model is not what ranks the subjects. On multi\_swebench the agent harness explains 76\% of the variance in subject accuracy and the model only 21\%, so a strength keyed on the model name ranks the wrong thing.

\subsection{T4: Item difficulty is worth the most, but content predicts it too weakly}
\label{sec:t4}

Item difficulty has the largest ceiling of all ($-0.0662$; Table~\ref{tab:ceilings}), and nearly all of it ($-0.0592$) concerns items that no revealed label has touched, so it would have to come from the item's content. We tried three kinds of content signal: text embeddings, LLM ratings on a rubric (ADeLe~\citep{zhou2025adele} or a solution-focused rubric), and one holistic LLM rating per item (Sec.~\ref{sec:approaches}). Their rank correlation with true difficulty on held-out benchmarks is about 0 for embeddings, at most 0.25 for the rubrics, and 0.33 for the holistic rating, the last on a different measure. To see how good an estimate must be before it pays off, we replaced the real estimates with synthetic ones whose rank correlation with true difficulty we controlled. On the streaming simulator, using the items with rubric ratings, a correlation of 0.2 gave no measurable gain ($-0.002 \pm 0.004$), 0.4 gave $-0.011$ and 0.6 gave $-0.027$, so an estimate needs a correlation of about 0.4. Our real estimates fall short of this bar. The best rubric gains only $-0.0040 \pm 0.0017$ on the same simulator, and in local evaluation the holistic rating gains only $-0.0014$.

Content predicts difficulty poorly, we think, because most of what makes an item hard is not written in it. How much work a task requires, such as the length of the patch that solves it, predicts how often subjects succeed ($\rho = -0.36$ on multi\_swebench and $-0.53$ on researchcodebench), yet it is recorded only in fields that \code{predict()} never receives. The rubric therefore works best where the text is the whole task, as in competition mathematics (matharena, 0.54--0.56) and code repair (multi\_swebench, 0.32--0.35), and worst where the task depends on material the predictor cannot see, as in document retrieval (mmdocrag, 0.07--0.08), web navigation (real\_webagents, 0.05--0.15) and research code (researchcodebench, 0.07--0.21). Text embeddings have a further problem, since they capture what an item is about rather than how hard it is. Finally, part of the gap cannot be closed by any content, because the models themselves are not consistent. On items that look identical, the same model gets different outcomes in 45.5\% of cases on swe\_rebench and 39.8\% on matharena, which alone sets a Brier floor of 0.06--0.08 on those items.

Published transfer of difficulty to unseen benchmarks stops at about 0.23--0.30~\citep{krsteski2026predicting}, also below the correlation of about 0.4 that a visible gain needs. That, and not a belief that the direction is closed, is why we stopped here. The selected submission therefore uses no content-derived difficulty.

\subsection{T5: Choosing which labels to reveal is worth little until difficulty estimates improve}
\label{sec:t5}

Even on the oracle simulator (Sec.~\ref{sec:eval}), which knows each item's true difficulty and discrimination, choosing which labels to reveal lowers ALC by at most 0.0057 under the competition's rules (Table~\ref{tab:ceilings}). With our current difficulty estimates, whose correlation with the truth is about 0.33, the gain under the same rules is about nothing, and the quality of the difficulty estimate is what limits it.

Difficulty matters most because it gates the gain, while discrimination only adds to it. In a version of the simulator where labels can be taken in any order, degrading only the difficulty estimate to a correlation of 0.3 with the truth cut the gain from 0.0108 to 0.0013, while degrading only the discrimination estimate as much kept 0.0063. Our explanation is that adaptive selection must first find the items on which each subject has about an even chance, and only then can discrimination sharpen the choice among them. The organizers' lab reports a much larger benefit from choosing items, recovering a model ranking with rank correlation 0.96 from 5\% of items~\citep{ramprasath2026}. Their setting differs from ours in its goal, the size of the item pool and the budget, and it includes items far more discriminating than any we fit.

Difficulty is worth far more when used to predict than when used to choose labels. In the simulator version where labels can be taken in any order, using difficulty alone, giving the predictor each item's true difficulty lowers ALC by 0.0970, while also choosing labels by it lowers ALC by only another 0.0041. Choosing labels for a predictor that ignores difficulty even hurts at high budgets, raising $\B{31}$ from 0.1919 to 0.1965. The selected submission therefore ships without \code{labeling.py}.

\section{Limitations}
\label{sec:limitations}

Four limitations bear on how far our conclusions carry over. First, everything we learned about what transfers comes from six training benchmarks, five of them usable as held-out folds, and our confidence intervals resample subject--benchmark pairs within those folds, so they do not cover the variation between benchmarks that the hidden evaluation adds. Second, our offline setups differ from the hidden evaluation. Local-evaluation episodes have many subjects per benchmark, whereas the online draws have one or two, so gains that rely on other subjects' labels (T2) may be smaller there. Third, terms, constants and the final submission were chosen by their effect in local evaluation. Repeated online submissions of identical code showed that the formative scores could not separate our closest candidates, so the choice rests on the same folds we report on, and the reported scores are likely optimistic. Fourth, the content-based difficulty estimates come from LLMs that may have seen the training benchmarks, or the papers and websites they draw on, during pretraining, which could inflate their correlation with difficulty; we have not tested this.

\section{Conclusion}
\label{sec:conclusion}

Predicting how an AI system will fare on a benchmark it has never seen turned out to depend less on what can be learned in advance than on how the little the evaluation reveals is used. Training data could not tell us how hard a new benchmark is, nor rank its subjects or items well enough to matter. What worked was to start from an honest default and let the labels of the other subjects on the same benchmark move it. The ceilings we measured show how much remains. Item difficulty alone would be worth far more than everything we recovered, and most of what drives it sits in fields the predictor never sees. Two changes to the setting could open this up. Releasing harmless statistics derived from the grading fields, such as the expected size of an answer, would give content-based estimates something to work with. Running a fixed set of anchor models on every benchmark would let model rankings be learned across benchmarks. Within our own approach, the open question is how much of the gain from other subjects' labels survives when only one or two subjects share a benchmark.

{\small
\bibliographystyle{plainnat}
\bibliography{refs}
}

\appendix

\section{Models, data and tools}
\label{app:models}

Table~\ref{tab:models} lists every model used by the approaches in Table~\ref{tab:approaches} and where it runs. The selected submission, \code{centered_prior}, uses none of them: it makes no network or API calls and needs only the Python standard library.

\begin{table}[h]
  \centering
  \small
  \caption{Models used by the approaches in Table~\ref{tab:approaches}. Each LLM is called once per unique item, and its answer is reused for the rest of the run.}
  \label{tab:models}
  \begin{tabularx}{\linewidth}{@{}P{0.2\linewidth}P{0.17\linewidth}P{0.2\linewidth}Y@{}}
    \toprule
    Model & Where it runs & Used by & Settings \\
    \midrule
    \code{BAAI/bge-small-en-v1.5} & locally, on CPU & \code{embed_fixed}, \code{embed}, \code{adele}, \code{rubric} & Text embeddings for the router and, in the embedding approaches, the difficulty regression. \\
    OpenAI gpt-6-luna & OpenAI API, at scoring time & \code{holistic}, \code{llm_target} & Chat Completions API with the default reasoning effort. \\
    OpenAI gpt-6-luna & OpenAI API, at scoring time & \code{adele}, \code{rubric} & Responses API with reasoning effort low and a JSON schema for the output. \\
    OpenAI gpt-6.1-terra & OpenAI API, experiments only & -- & Compared with gpt-6-luna as a rater; not used in any submission. \\
    \bottomrule
  \end{tabularx}
\end{table}

\begin{itemize}
  \item \textbf{Training data.} All submissions were trained on the six benchmarks of measurement-db at revision \code{bc8204d8}. A further 147 public benchmarks from measurement-db were used only in experiments.
  \item \textbf{Web search and browsing.} Not used at scoring time.
  \item \textbf{LLM coding assistants.} We used Claude Code (Anthropic) for implementation, scripts and organizing results. Method decisions and experiment design were our own.
\end{itemize}

\section{Holistic difficulty prompt}
\label{app:prompts}

\code{holistic} and \code{llm_target} send the prompt below, once per item. \texttt{\{features\}} is replaced by the item's features, cut to 400 characters, and \texttt{\{content\}} by the item text. If the item text is longer than 6,000 characters, only its first and last 3,000 characters are kept, joined by a line reading \texttt{...[TRUNCATED]...}. The first integer in the reply is taken as the rating and mapped to the IRT difficulty scale by a linear fit on 683 training items.

\begin{lstlisting}
You will see one benchmark question or task given to AI systems.
Estimate what percentage of contemporary state-of-the-art AI systems
(frontier LLMs and agents of the 2025-2026 generation) would answer it
correctly on a single attempt, meaning their final answer would be GRADED AS
CORRECT by the benchmark's checker (not merely produce some answer). Consider
the knowledge required, reasoning depth, ambiguity, context length, and how
precise the expected output is.

Reply with ONLY one integer between 0 and 100. No words, no %, no fraction.

--- TASK FEATURES: {features}
--- TASK (may be truncated) ---
{content}
\end{lstlisting}

\section{Solution-focused rubric}
\label{app:rubric}

\code{rubric} sends the text below as fixed instructions, the same for every item, and sends the item as input in this form:
\begin{lstlisting}
TASK TEXT:
{text}

Follow the four stages and return the result.
\end{lstlisting}
Here \texttt{\{text\}} is the item text followed by its features. If it is longer than 8,000 characters, only its first 6,000 and last 2,000 characters are kept. The reply must follow a JSON schema with four parts in this order: the plan as a list of lines, the five counts, the ten scores as integers from 0 to 5, and the three success probabilities. The ten scores, the logarithm of one plus each count and the logit of each probability give 18 features, and one ridge regression shared across benchmarks maps them to difficulty.

\begin{lstlisting}
You estimate how hard a task is for autonomous AI agents: LLM-based systems that work through the task with the tools it calls for (code execution and a repository, a web browser, document or image viewers, a terminal). Many different agents attempt each task; harder tasks are solved by fewer of them.

You see ONLY the task text. The environment it refers to (code repository, website, document, image, dataset) is hidden from you. Infer its typical properties from the text, as an experienced practitioner would. Do NOT solve the task and do not try to produce its answer.

Work in this order:
1. PLAN: sketch how a competent agent would solve the task, as a short list of concrete steps (at most 12 lines; group trivial actions). Name what must be found, read, computed, changed or checked.
2. COUNTS: from your plan, estimate the quantities below. Count; do not guess a round number.
3. SCORES: rate each dimension 0-5 using its anchors. Rate each dimension on its own; use the full range across tasks of all kinds, not relative to other tasks of the same kind.
4. SUCCESS: estimate the probability that each agent tier solves the task completely and correctly.

=== COUNTS ===
n_steps: number of distinct actions or reasoning steps in your plan at the granularity of one tool call, one page visit, one edit, or one derivation step.
n_sources: number of distinct places the needed information or code lives (files, pages, sites, documents, tables/figures). 0 if everything is in the task text.
n_constraints: number of explicit or implicit conditions the final answer or artefact must satisfy at once.
change_lines: for tasks that modify or write code/files, the approximate number of lines a correct change adds or edits; 0 if the task produces only an answer.
expert_minutes: minutes an expert who is already familiar with the environment would need.

=== SCORES (0-5) ===
steps (length of the solution)
  0 a single lookup, edit or calculation
  1 2-3 steps
  2 4-5 steps
  3 6-10 steps
  4 11-20 steps
  5 more than 20 steps, or open-ended iteration
change_size (size of what must be produced or modified; answers only = 0)
  0 a short answer, or a one-line/config change
  1 under 10 lines inside one function
  2 10-30 lines in one file
  3 changes across 2-3 files, or a 30-100 line program
  4 more than 3 files, a new module, or a 100-300 line program
  5 system-wide redesign, an end-to-end pipeline, or more than 300 lines
hints (how much the text gives away the solution and where to act)
  0 the exact fix, answer path or commands are given
  1 complete steps or the exact location (file and line, stack trace, exact page/field) are given
  2 the approach or the relevant component is named
  3 only the general area or a vague direction
  4 only symptoms or the goal; the agent must work out where and how
  5 the text points in a misleading direction
spec_gaps (how fully the success criteria are specified)
  0 exact inputs, outputs and success criteria
  1 small blanks with one obvious sensible reading
  2 several details must be inferred, but a reasonable reading exists
  3 ambiguous: multiple valid readings, or hidden interface/naming/format requirements are likely
  4 important requirements are implicit and easy to get wrong
  5 what counts as success is essentially unstated
sources (where the needed information comes from)
  0 everything needed is in the task text
  1 one known location (one file, one page, one table)
  2 one location that must first be found
  3 2-3 locations that must be combined
  4 many locations, or information spread across a long document/codebase
  5 must be discovered by open-ended search or exploration with backtracking
constraints (coordination of conditions and items)
  0 retrieve or produce one thing, no conditions
  1 one simple condition
  2 compare two items, or 2-3 independent conditions
  3 filter, aggregate or rank over a set; or 4-5 conditions
  4 conditions that interact (choosing one affects others)
  5 joint optimisation or satisfying many entangled constraints at once
perception (non-text evidence that must be read precisely)
  0 text only
  1 simple structured text (short table, list, config)
  2 a large table, or reading values from a simple chart
  3 charts, plots or screenshots that must be read accurately
  4 several images/figures that must be cross-referenced, or fine visual detail
  5 small or dense visual detail across many images, or precise spatial/visual reasoning
novelty (is there a known recipe?)
  0 textbook idiom or routine procedure
  1 a common pattern with minor adaptation
  2 a known technique applied to new specifics
  3 several techniques must be combined non-obviously
  4 no standard recipe; needs insight or creative reasoning
  5 research-level, adversarial, or a genuinely novel problem
verifiability (can the agent check its own result before finishing?)
  0 a test, expected output or exact answer check is available
  1 easy to check by running or re-reading
  2 a check is possible with some effort (write a quick test, recompute)
  3 only partial checks are possible
  4 correctness is subtle or judged by a hidden grader
  5 practically no way to know if the result is right
fragility (how unforgiving execution is)
  0 any reasonable attempt succeeds; retries are free
  1 minor slips are tolerated
  2 exact values or formats matter in a few places
  3 strict exact match of state/format, or many dependent steps where one slip propagates
  4 long dependent chain with costly or hard-to-undo mistakes, or a changing environment
  5 irreversible actions, a dynamic environment, or a single exact result with no partial credit after a long process

=== SUCCESS ===
p_weak: a small open-weight model in a basic tool loop.
p_typical: a typical commercial LLM agent.
p_strong: the strongest available agents with long reasoning and good tooling.
Give probabilities between 0.01 and 0.99, with p_weak <= p_typical <= p_strong.
\end{lstlisting}

\section{ADeLe rubric}
\label{app:adele}

\code{adele} rates the 18 demand dimensions of ADeLe~\citep{zhou2025adele}, listed in Table~\ref{tab:adele}. Each dimension's rubric describes six levels, from 0 to 5, and is taken unchanged from the ADeLe repository at commit \code{a937223}, released under the MIT license.\footnote{\url{https://github.com/Kinds-of-Intelligence-CFI/ADeLe-AIEvaluation}, directory \code{src/adele/rubrics/data_v1}.} The 18 rubrics together run to about 14,500 words, so we do not reproduce them here.

\begin{table}[H]
  \centering
  \footnotesize
  \caption{The 18 ADeLe demand dimensions.}
  \label{tab:adele}
  \begin{tabular}{@{}ll@{\hspace{1em}}ll@{}}
    \toprule
    Code & Dimension & Code & Dimension \\
    \midrule
    AS  & Attention and Scan                          & SNs & Spatio-physical Reasoning \\
    CEc & Verbal Comprehension                        & KNa & Knowledge of Applied Sciences \\
    CEe & Verbal Expression                           & KNc & Customary Everyday Knowledge \\
    CL  & Conceptualisation, Learning and Abstraction & KNf & Knowledge of Formal Sciences \\
    MCr & Identifying Relevant Information            & KNn & Knowledge of Natural Sciences \\
    MCt & Critical Thinking Processes                 & KNs & Knowledge of Social Sciences and Humanities \\
    MCu & Calibrating Knowns and Unknowns             & AT  & Atypicality \\
    MS  & Mind Modelling and Social Cognition         & VO  & Volume \\
    QLl & Logical Reasoning                           &     & \\
    QLq & Quantitative Reasoning                      &     & \\
    \bottomrule
  \end{tabular}
\end{table}

All 18 dimensions are rated in one call per item. The fixed instructions are the sentence below, followed by the 18 rubrics, each under a heading of the form \texttt{=== RUBRIC AS: Attention and Scan ===}.
\begin{lstlisting}
You annotate the demands a TASK INSTANCE places on whoever solves it. Below are 18 rubrics, each describing six levels (0 to 5) of one demand. Score every demand independently, strictly by its own rubric, as an integer 0-5.
\end{lstlisting}
The item is sent as input in this form, where \texttt{\{text\}} is the item text followed by its features, cut to its first 6,000 and last 2,000 characters if it is longer than 8,000:
\begin{lstlisting}
TASK INSTANCE:
{text}

Return the level of each of the 18 demands for this TASK INSTANCE.
\end{lstlisting}
The reply is a JSON object with one integer from 0 to 5 per dimension, and one ridge regression shared across benchmarks maps the 18 levels to difficulty.

\end{document}